\documentclass[10pt]{article}
\usepackage[preprint]{tmlr}
\usepackage{amsmath,amssymb,graphicx,booktabs}
\usepackage[hidelinks]{hyperref}
\usepackage{url}
\providecommand{\doi}[1]{\href{https://doi.org/#1}{doi:~\nolinkurl{#1}}}
\DeclareMathOperator{\sgn}{sign}
\title{Supervised Hebbian Class Networks: Regression Without Backpropagation}
\author{\name John Loverich\\
\href{mailto:john.loverich@gmail.com}{\texttt{john.loverich@gmail.com}}\\
Code: \href{https://github.com/jloveric/hebbian-networks-regression}{\texttt{https://github.com/jloveric/hebbian-networks-regression}}}
\begin{document}
\frenchspacing
\maketitle

\begin{abstract}
This paper shows how to use supervised Hebbian class networks for regression. The idea is to use the sign of the prediction error to guide a Hebbian update in every layer. For scalar curve fitting, there is one prediction, so every hidden neuron can use the same error sign. For implicit image representation, the network predicts red, green, and blue at a given position. Each hidden neuron contributes to one color channel and uses that channel's error sign. For image generation, an autoencoder learns to reconstruct an image with 12,288 output values. There are too many outputs to assign a hidden neuron to each one, so each hidden neuron takes a vote over a group of output errors. This lets the encoder and decoder learn together without backpropagation or a separately fitted readout.
\end{abstract}

\section{Regression with Class Networks}
This paper shows how to apply supervised Hebbian class networks to three problems: curve fitting, implicit image representation, and image generation. In curve fitting, the network predicts the value of a function at a given $x$. For implicit image representation, the network learns a function that maps a pixel's coordinates $(x,y)$ to its red, green, and blue values. For image generation, a Hebbian autoencoder learns to reconstruct CelebA images, and its trained decoder generates new images from sampled embeddings.

Each numerical output is called an \emph{output class}. The curve has one class. The implicit image representation has three, one per color at a given pixel. The CelebA autoencoder predicts all $64\times64\times3=12{,}288$ color values in one forward pass, one class per color channel at each pixel. For each class, a prediction below the target gives a teaching sign of $+1$, a prediction above the target gives $-1$, and an exact match gives $0$. The autoencoder also tests a tolerance that gives $0$ when a channel is close enough to its target.

\begin{figure}[!ht]
\centering\includegraphics[width=.92\linewidth]{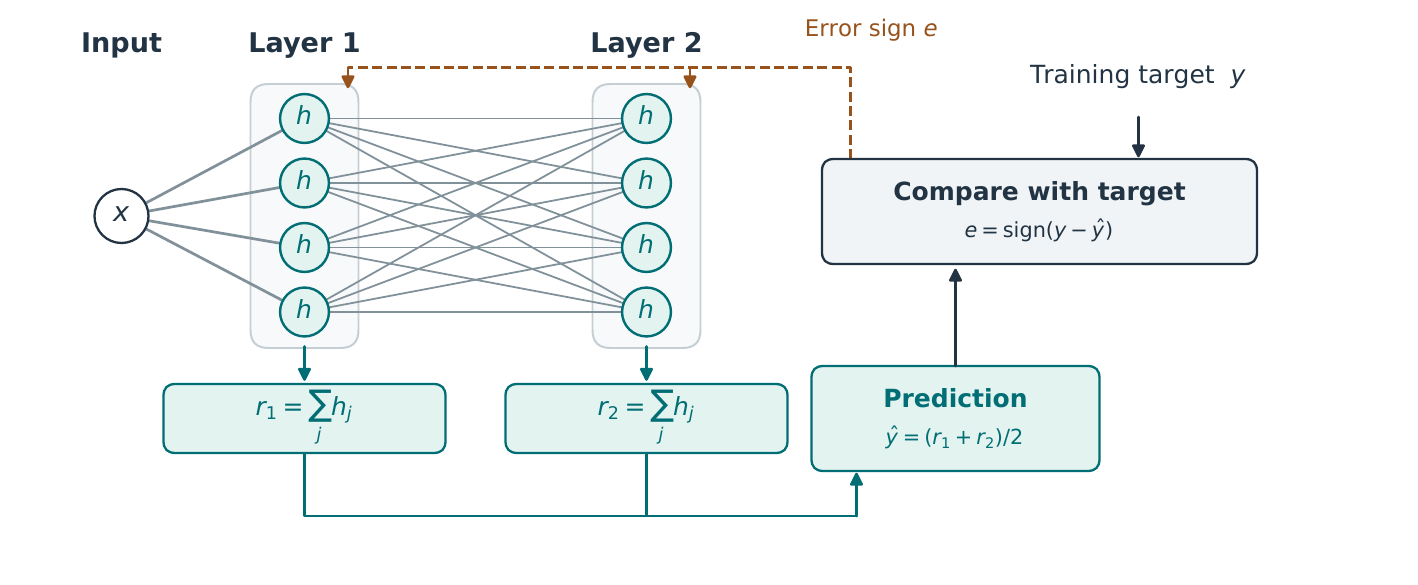}
\caption{A scalar regressor with two fully connected layers. Each layer sums its signed neuron activities to give an estimate $r_1$ or $r_2$. The prediction is their average. Dashed arrows send the sign $e$ of the final prediction error to all layers during training.}
\label{fig:network}
\end{figure}

In the curve and implicit image models, each neuron contributes its signed activity $h$ to one class. Figure~\ref{fig:network} shows how the layers combine their activities to predict a scalar output. For an RGB image, each layer sums activities separately for red, green, and blue. In the CelebA autoencoder, each hidden neuron combines the error signs from a fixed group of the 12,288 classes. Each output neuron predicts one class and uses its error sign for training.

\section{Forward pass with competitive activations and signed pooling}
\label{sec:prediction}
For a vector of $K$ continuous targets, the network estimates all $K$ values in one forward pass.

Let $u$ denote a layer's input. In the first layer, $u=x$, the network input. In later layers, $u$ is the previous layer's activity vector. Neuron $j$ computes $z_j=b_j+\sum_i w_{ij}u_i$, where $w_{ij}$ is the weight on input $i$ and $b_j$ is the bias.

\begin{figure}[!ht]
\centering\includegraphics[width=.95\linewidth]{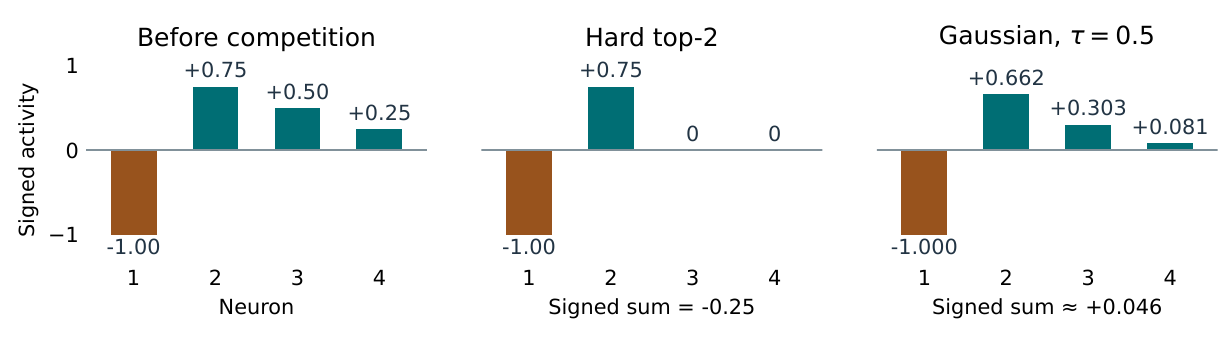}
\caption{One input example, four neurons, and two ways to compute their activities. Neuron 1 keeps its negative sign under both rules. When all four estimate one output, their signed sum gives the layer estimate, $-0.25$ after hard top-2 selection and about $+0.046$ after Gaussian competition.}
\label{fig:pooling}
\end{figure}

A \emph{competition pool} is a group of neurons in the same layer. For each example, the neurons in a pool compete by the magnitude of $z_j$. Every neuron still connects to every input of the layer. Figure~\ref{fig:pooling} shows two ways to compute the activity $h_j$ after competition.

\paragraph{Hard top-$k$.} Keep the $k$ values with the largest magnitudes in each pool, including their signs, and set the rest to zero. This is hard thresholding \citep{shen2018}, as used in Eq.~(2) of the class network classifier \citep{loverich2026}. For example, with $k=2$, the pool $(-1,0.75,0.50,0.25)$ becomes $(-1,0.75,0,0)$. The first CelebA encoder layer uses this rule.

\paragraph{Gaussian competition.} Let $m$ be the largest magnitude in the pool for this example. The neuron with magnitude $m$ keeps its full activity. For the others, the farther $|z_j|$ falls below $m$, the smaller the fraction of $z_j$ that remains. The width $\tau>0$ controls how quickly that fraction falls.
\begin{equation}
 h_j=z_j\exp(-d_j^2/2), \qquad
 d_j=\min\!\left(13,\frac{\big|m-|z_j|\big|}{m\tau}\right).
 \label{eq:competition}
\end{equation}
If $m=0$, all activities are zero. For example, with $m=1$ and $\tau=0.5$, a neuron with $z_j=0.5$ keeps about 61\% of its activity, giving $h_j\approx0.30$. The cap on $d_j$ keeps the exponential factor within the numerical range used here. Soft competition also appears in SoftHebb, where a softmax sets the activities used for unsupervised Hebbian learning \citep{journe2023}.

\paragraph{Signed pooling.} For curve fitting and implicit image representation, each layer adds the activities of the neurons assigned to each output. Let $P_{\ell k}$ denote those neurons for output $k$ in layer $\ell$. Their sum $r_{\ell k}$ is the layer's estimate. Averaging these estimates over all $L$ layers gives $a_k$.
\begin{equation}
 r_{\ell k}=\sum_{j\in P_{\ell k}} h_j,
 \qquad
 a_k=\frac{1}{L}\sum_{\ell=1}^{L} r_{\ell k}.
 \label{eq:output}
\end{equation}
For scalar regression the prediction is $\hat y_k=a_k$. For the implicit image representation, clip $a_k$ to $[-1,1]$ and round to the nearest of 256 equally spaced values in that interval. Apply the same conversion to the target.

The CelebA decoder predicts each channel from one dense output neuron. Its signed activity is $h_k=b_k+\sum_i w_{ik}u_i$, where $u$ contains the activities of the final hidden layer. The bias $b_k$ is the weight on a constant input of one. Hebbian Lion updates it by the same rule as the other weights entering neuron $k$. On the RGB intensity scale $[0,1]$, its prediction is
\begin{equation}
 \hat I_k=\frac{\operatorname{round}\!\left(255\min(1,|h_k|)\right)}{255}.
 \label{eq:intensity}
\end{equation}
On the training scale, $\hat y_k=2\hat I_k-1$. The output neuron's teaching signal is $s_k=e_k$, where $e_k$ is zero within the chosen tolerance and gives the direction of the error outside it (Eq.~\ref{eq:celeba-tolerance}). For each contributing image, the bias input of one gives the signed coactivity $1\cdot h_k e_k=h_k e_k$. Hebbian Lion uses its minibatch average to update $b_k$ (Eqs.~\ref{eq:observations}--\ref{eq:update}). Because the local update uses the signed $h_k$, a positive teaching sign reinforces activity of either sign and a negative teaching sign suppresses it.

Draw the initial weights and biases independently from zero-mean normal distributions with standard deviations $1/\sqrt{F}$ and $0.35$, respectively, where $F$ counts the inputs to the neuron. For the CelebA autoencoder, multiply the initial weights and biases of the RGB output layer by $0.12$.

\section{Supervised Hebbian learning from output error signs}
If the curve prediction is too low, the training example favors weight changes that raise the weighted input of every active neuron. Each layer sums signed activities, so a neuron with positive activity can help by adding more, and one with negative activity can help by subtracting less. For a positive input, increasing its weight raises the weighted sum. For a negative input, decreasing its weight does the same. If the prediction is too high, both directions reverse. To adjust the direction of Hebbian learning for neuron $j$, multiply the sign of the network's prediction error by the sign of the neuron's activity $h_j$. This product is the neuron's teaching sign. Different examples in a minibatch can favor opposite changes to the same weight.

With zero tolerance, the target $y_k$ and prediction $\hat y_k$ give the error sign $e_k$ for output class $k$.
\begin{equation}
 e_k=\sgn(y_k-\hat y_k),\qquad \sgn(0)=0 .
 \label{eq:sign}
\end{equation}
For neuron $j$ with activity $h_j$, set the teaching sign to $s_j=e_k\sgn(h_j)$. For the weight $w_{ij}$ on input $u_i$, this example contributes the signed activity product
\[
 u_i h_j s_j = u_i |h_j| e_k .
\]
\begin{figure}[!ht]
\centering\includegraphics[width=.94\linewidth]{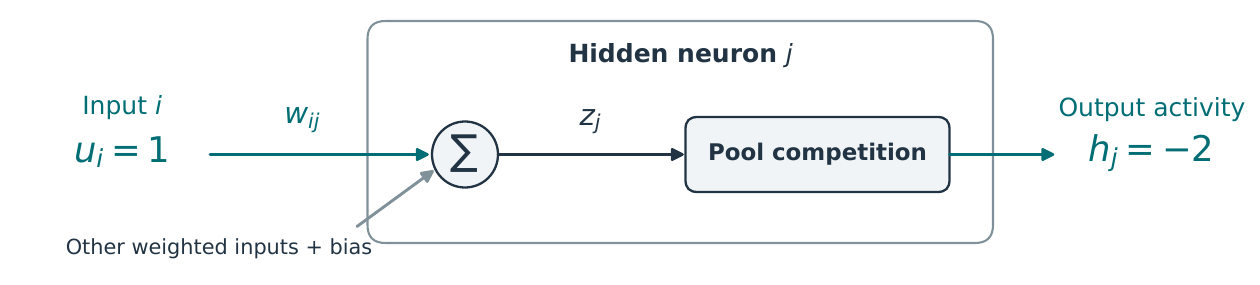}
\caption{One incoming connection of hidden neuron $j$. The weight $w_{ij}$ multiplies input $u_i$. The neuron adds all weighted inputs and its bias to form $z_j$. Competition with the other neurons in its pool gives its output activity $h_j$. Both $u_i$ and $h_j$ are recorded on the same forward pass, before any weights change.}
\label{fig:neuron-connection}
\end{figure}

In Figure~\ref{fig:neuron-connection}, $u_i=1$ and neuron $j$ contributes $h_j=-2$ to the layer sum. The prediction is too low, so the teaching sign is $s_j=(+1)\sgn(-2)=-1$. The signed activity product is $1\times(-2)\times(-1)=+2$. Its positive sign means this example favors increasing $w_{ij}$. After the minibatch, Hebbian Lion averages these products over the contributing examples and uses the average and its history to choose the direction of the weight step.

Suppose the weighted inputs and bias sum to $z_j=-2$. Repeat the calculation with the same inputs, changing only $w_{ij}$ by $+0.01$. Since $u_i=1$, the term $w_{ij}u_i$ increases by $0.01$ whatever the starting weight. The new sum is $-1.99$. If competition keeps the neuron's full activity on both passes, its contribution to the layer sum rises from $-2$ to $-1.99$.

The same rule applies to each color in the implicit image. A CelebA output neuron predicts intensity from the \emph{magnitude} of its activity, so it uses $s_k=e_k$ directly. A positive error sign favors a larger magnitude. \citet{lemouel2014} used a teaching sign to train pools of spiking neurons. A pool that fired too little for its assigned class received a positive sign, and one that fired too much for another class received a negative sign. Learning stopped for that example once the spike count met the class margin.

\paragraph{Joint training.} Each minibatch passes through all layers before any weight changes. Every layer computes its update from the activities recorded on that pass and the signs of the errors in the final prediction. In the autoencoder this includes the encoder, the bottleneck layer and the decoder from the first minibatch onward.
\begin{enumerate}
\item Pass every example through the network. Save the input and activity of each neuron.
\item Pool the activities into output values. Compare each final output with its target to obtain $e_k$.
\item Compute each neuron's teaching signal. For an autoencoder hidden neuron, add the signed votes from its assigned outputs (Section~\ref{sec:grouped-signs}).
\item Average the signed activity products and squared activities. In the coordinate networks and the autoencoder output layer, count one contribution per active neuron per example with a nonzero teaching sign. In the autoencoder hidden layers, count one contribution per nonzero vote at an active neuron, even when opposite votes cancel. Update its incoming weights and bias using the chosen Lion rule. The next minibatch uses the updated network.
\end{enumerate}

\subsection{Minibatch estimates of signed coactivity and squared activity}
In the coordinate networks and the autoencoder output layer, each contributing example supplies the signed activity product $u_i h_j s_j$. With $u_i>0$, $h_j<0$, and $s_j=+1$, this example contributes a negative term to the minibatch average $A_{ij}$.

Let $B_j$ be the examples in a minibatch for which $s_j$ and $h_j$ are both nonzero. Using $b$ to index an example, calculate
\begin{equation}
 A_{ij}=\frac{1}{|B_j|}\sum_{b\in B_j}u_{bi}h_{bj}s_{bj},
 \qquad
 Q_j=\frac{1}{|B_j|}\sum_{b\in B_j} h_{bj}^2 .
 \label{eq:observations}
\end{equation}
Here $A_{ij}$ measures signed coactivity and $Q_j$ measures the mean squared activity of neuron $j$. Skip the neuron when $B_j$ is empty. Treat the bias as one more weight with a constant input of one.

\subsection{Hebbian Lion weight updates}
\citet{loverich2026} adapted the Lion optimizer of \citet{chen2023} to use Hebbian coactivity. For regression, the update combines the current coactivity $A_{ij}$ with its running average $M_{ij}$. For an active neuron, compute $S_{ij}$ using the old $M_{ij}$, then update the running average,
\begin{equation}
 S_{ij}=0.125 M_{ij}+0.875 A_{ij},\qquad
 M_{ij}\leftarrow 0.99 M_{ij}+0.01 A_{ij}.
 \label{eq:history}
\end{equation}
The running average starts at zero. An inactive neuron retains its previous average and weights.

Let $d_{\rm in}$ count the inputs to a neuron, including the constant input for its bias. Following Eqs.~(7) and (8) of \citet{loverich2026}, set $D_{ij}=\sgn(S_{ij})/\sqrt{d_{\rm in}}$. For a step size $\eta$, the semi-implicit update is
\begin{equation}
 w_{ij}\ \leftarrow\
 \frac{w_{ij}+\eta D_{ij}}{1+\eta Q_j}.
 \label{eq:update}
\end{equation}
The division by $\sqrt{d_{\rm in}}$ bounds the length of the signed step across all incoming weights of a neuron by $\eta$. The denominator shrinks the incoming weights more strongly at a neuron with larger squared activity. \citet{loverich2026} also described the explicit form $w_{ij}\leftarrow w_{ij}+\eta D_{ij}-\eta Q_j w_{ij}$, with the weight before the minibatch in the last term. The experiments reported here use the semi-implicit form. \citet{oja1982} used the postsynaptic neuron's squared activity to control weight growth.

Each run uses the same update throughout training. Each output supplies a teaching sign of $-1$, $0$, or $+1$. Given its teaching signal, each neuron updates its incoming weights from the activities at the two ends of each connection. The output comparison itself requires information from the whole network.

\subsection{Per-neuron step sizes from sign agreement}
In an earlier image fit, using larger steps near the output cut the error on the training image by more than half. This motivated a rule that lets each neuron adjust its own step during training.

The delta-bar-delta rule of \citet{jacobs1988} adjusted each weight's step by comparing the sign of its current derivative with the sign of its running average. Here the comparison uses Hebbian coactivities, and all incoming weights of a neuron share one step.

In the adaptive form of semi-implicit Lion, all layers share the cosine step-size schedule $\eta_t$. Each neuron $j$ keeps a step multiplier $g_j$, initialized to one. For each active neuron, $a_{j,t}$ is the average sign agreement between the current coactivity $A_{ij}$ and the old history $M_{ij}$ over its $d_{\rm in}$ incoming weights, including the bias. Matching nonzero signs count as $+1$, opposite signs as $-1$, and a zero on either side counts as $0$. This average is over weights within minibatch $t$. The multiplier $g_{j,t}$ carries over from one minibatch to the next.
\begin{equation}
 a_{j,t}=\frac{1}{d_{\rm in}}\sum_i\sgn(M_{ij})\sgn(A_{ij}),
 \qquad g_{j,t}=\operatorname{clip}\!\left(g_{j,t-1}\,0.99^{-a_{j,t}},\,0.01,\,1\right).
 \label{eq:agreement}
\end{equation}
For example, if 40\% of the incoming weights agree and 60\% disagree, then $a_{j,t}=-0.2$. One such minibatch multiplies the previous step multiplier by $0.99^{0.2}\approx0.998$. Starting from one, 2,292 such updates reach the lower bound of $0.01$. Positive agreement on intervening minibatches offsets some of this decrease, up to the upper bound of one. On minibatch $t$, every incoming weight of neuron $j$, including its bias, takes the same step size $\eta_t g_{j,t}$. The adaptive semi-implicit weight update is
\begin{equation}
 w_{ij,t}=\frac{w_{ij,t-1}+\eta_t g_{j,t} D_{ij}}{1+\eta_t g_{j,t} Q_j}.
 \label{eq:adaptive-update}
\end{equation}
Here $D_{ij}$ and $Q_j$ are the direction and mean squared activity for the current minibatch. A neuron with no contributing examples keeps its previous multiplier and weights.

\subsection{Grouping output errors when there are more classes than neurons in a layer}
\label{sec:grouped-signs}
When a network predicts an entire image, it can have far more outputs than neurons in a hidden layer. The CelebA autoencoder, for example, predicts 12,288 channel values through a bottleneck of 256 neurons. Each bottleneck neuron helps predict many outputs. To train it, the network combines the error signs from a group of those outputs.

\begin{figure}[!ht]
\centering\includegraphics[width=.85\linewidth]{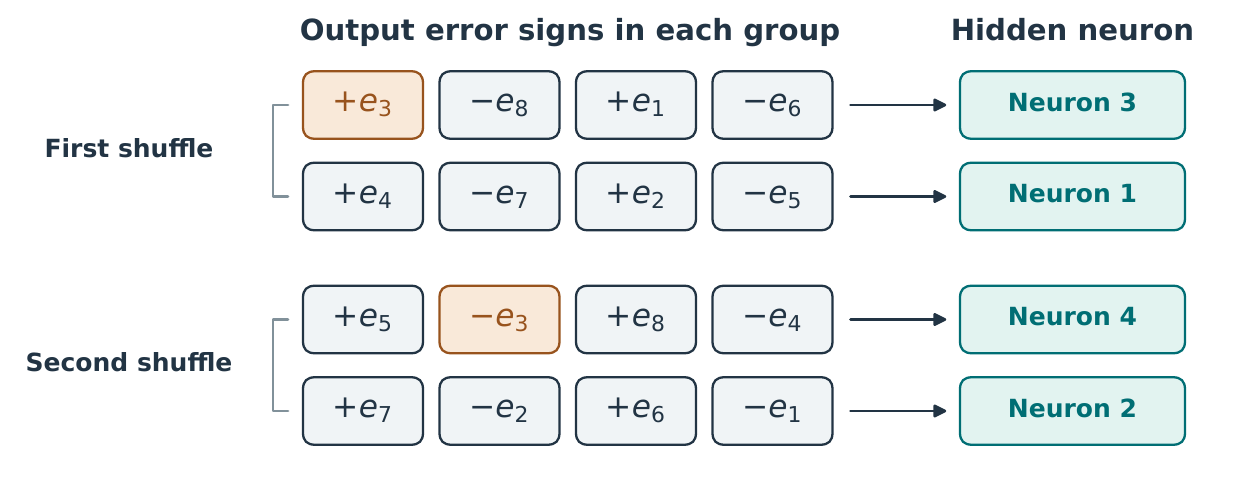}
\caption{Eight output error signs assigned to four neurons in one hidden layer. Read across a row to see which signs a neuron adds or subtracts. For example, neuron 3 adds $e_3$ and neuron 4 subtracts $e_3$. These assignments stay fixed as the error signs change from image to image.}
\label{fig:output-groups}
\end{figure}

Figure~\ref{fig:output-groups} shows how to assign eight outputs to four hidden neurons. Shuffle the eight output indices and split them into two groups of four. Shuffle the same eight indices again and split them into two more groups. Mix the four groups and give one to each neuron. Each output now teaches two neurons in this layer, one from each shuffle.

Make one assignment per hidden layer and keep it fixed throughout training. In each shuffle, use half as many groups as there are hidden neurons. Choose the layer width so the outputs split evenly and each group has an even number of outputs. The two shuffles then give every hidden neuron one group. At the CelebA bottleneck, each shuffle gives 128 groups of 96 outputs. In the decoder hidden layer, each shuffle gives 1,536 groups of eight. Every output error sign teaches two of the 3,072 neurons.

Let $G_j$ be the group assigned to hidden neuron $j$ and $h_j$ its signed activity. Give alternate entries in the group fixed multipliers $v_{jk}=+1$ and $-1$, so half its error signs are added and half are subtracted. Take two outputs with opposite multipliers. If both errors exceed tolerance and the first output is too dark and the second too bright, their votes add. If both errors exceed tolerance in the same direction, their votes cancel. The assignments determine which errors teach each neuron during training. Each layer still connects to every neuron in the preceding layer. Summing the signed votes in each group gives a sparse projection of the output error signs. In direct feedback alignment, fixed random connections send output errors directly to each hidden layer \citep{nokland2016}. In one version of SuperSpike, \citet{zenke2018} used fixed random weights to combine output errors at each hidden neuron. The resulting signal scaled a synaptic trace computed from presynaptic spikes and a surrogate derivative of the postsynaptic spike response. \citet{frenkel2021} used fixed projections of error signs, and \citet{crafton2019} tested sparse feedback from output errors, down to one output per hidden neuron.

\begin{figure}[!ht]
\centering\includegraphics[width=.96\linewidth]{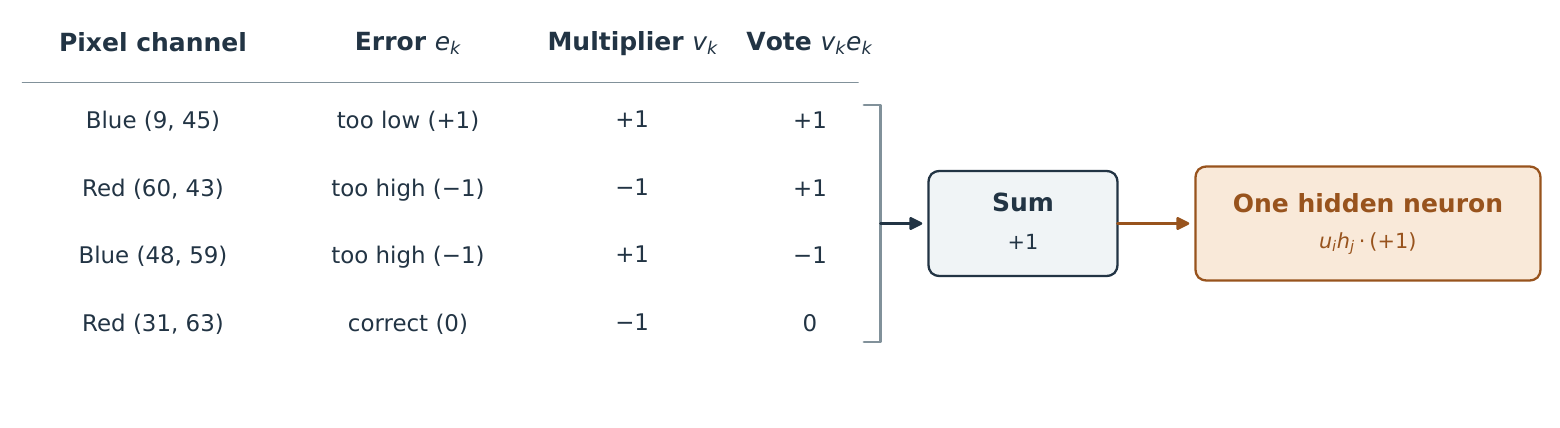}
\caption{Four of the 96 channels assigned to one bottleneck neuron. Suppose the other 92 match their targets. The three nonzero votes sum to $+1$, which multiplies the neuron's local activity product on this example.}
\label{fig:pixel-votes}
\end{figure}

Figure~\ref{fig:pixel-votes} shows how one neuron uses its group on a single image. For image $b$, the teaching signal is the vote sum $t_{bj}=\sum_{k\in G_j}v_{jk}e_{bk}$. Let $c_{bj}=\sum_{k\in G_j}|e_{bk}|$ count the channels in that group with errors outside tolerance. Opposite votes cancel in $t_{bj}$ and both count in $c_{bj}$. The total number of votes on images where neuron $j$ was active is $C_j=\sum_{b:\,h_{bj}\ne0}c_{bj}$. Divide the minibatch sums by this count.
\begin{equation}
 A_{ij}=\frac{1}{C_j}\sum_b u_{bi}h_{bj}t_{bj},\qquad
 Q_j=\frac{1}{C_j}\sum_b c_{bj} h_{bj}^2 .
 \label{eq:votes}
\end{equation}
Both sums run over the images in the current minibatch. An image on which neuron $j$ is inactive contributes zero to both sums. Skip the update if $C_j=0$. The output neurons use Equation~\ref{eq:observations} directly, with $s_k=e_k$.

\paragraph{Setting the hidden step from the votes.}
The first CelebA fits used a hidden step one tenth the size of the output step. The votes suggest a way to choose the hidden step during training. When most votes agree, they give the neuron a clear direction to change. When they nearly cancel, the neuron takes a smaller step. Count the votes separately on each image. For example, five positive and three negative votes on one image leave two votes out of eight. An image with the opposite split also contributes two to the minibatch total.

\begin{samepage}
Let $m_j$ count the images in the minibatch on which neuron $j$ is active and has at least one nonzero vote. The mean number of votes on those images is $\bar c_j=C_j/m_j$. At minibatch $t$, the output neurons take the scheduled step $\eta_t$. All four hidden layers use the same scale $\alpha=1/8$. In Equation~\ref{eq:update}, the step for neuron $j$'s incoming weights and bias is
\begin{equation}
 \eta_{j,t}=\eta_t\min\!\left(1,\;
 \alpha\sqrt{\bar c_j}\,
 \frac{\sum_{b:\,h_{bj}\ne0}|t_{bj}|}{C_j}\right).
 \label{eq:vote-step}
\end{equation}
\end{samepage}
The fraction measures how many votes remain after cancellation. With independent, equally likely positive and negative votes, the typical size of the vote sum grows as the square root of the vote count. The factor $\sqrt{\bar c_j}$ compensates for the smaller fraction that would otherwise remain in larger groups. With the five-to-three split on every contributing image, the neuron takes $(1/8)\sqrt{8}\,(2/8)\approx 0.088$ times the scheduled step.

\section{Experimental Results}
Table~\ref{tab:output-classes} gives the class count for each experiment. In the CelebA network, the 256 bottleneck neurons together cover all 12,288 classes. Each neuron uses 96 of them.

\begin{table}[!ht]
\centering
\caption{Output classes in the three regression problems. The last column gives the number of classes whose error signs teach one hidden neuron.}
\label{tab:output-classes}
\begin{tabular}{@{}l r l l@{}}
\toprule
Experiment & Classes & One class predicts & Classes per hidden neuron\\
\midrule
Sine fit & 1 & Curve value at $x$ & 1\\
Implicit image representation & 3 & One color at $(x,y)$ & 1 (its assigned color)\\
CelebA autoencoder & 12,288 & One color at one image position & 8, 16, 96, then 8\\
\bottomrule
\end{tabular}
\end{table}

\subsection{1D Curve Fitting}
Fitting a one-dimensional curve is a simple test of whether a Hebbian multilayer perceptron (MLP) can learn a function and predict its value between training points. A curve with a jump makes it easy to see where the approximation breaks down.

The target curve is
\[
y(x)=
\begin{cases}
0.5\sin(2\pi x),     & -1 \le x \le 0.25,\\
0.5\sin(2\pi x)+0.5, & 0.25 < x \le 1.
\end{cases}
\]
Its value jumps from $0.5$ to $1$ where both branches have zero limiting slope. The network input is $x$. Each fit uses 4,096 training points, 4,096 validation points, and 4,096 test points. All three sets come from one equally spaced grid. In each group of three points from left to right, the first is for training, the second for validation, and the third for testing. Error on the test points measures interpolation between training points.

The first hidden layer receives $(x,1)$. For each subsequent hidden layer, the network appends a constant $1$ to the previous layer's activity vector. Neuron $j$ has its own weight on the constant input, its bias $b_j$, which Hebbian Lion updates along with its other incoming weights. In the first layer, neuron $j$ therefore computes $z_j=w_{1j}x+b_j$ before competition. All neurons in a layer compete in one pool with Gaussian width $\tau=0.16$. The neuron with the largest activity magnitude keeps its full activity. Equation~\ref{eq:competition} gives the fraction retained by each of the other neurons. The scalar prediction is the average of the layers' signed activity sums (Eq.~\ref{eq:output}), with no additional output bias.

Each fit uses semi-implicit Lion for 640 epochs in batches of 64. Each neuron sets its step by sign agreement (Eq.~\ref{eq:agreement}). The shared step starts at $0.00075$ and decays along one half cosine. The reported test error uses the checkpoint with the lowest validation error. The single-layer fit rounds off the jump. Among the width-64 networks, median test error decreases from 0.02276 at four layers to 0.00961 at 24 layers (Table~\ref{tab:sine}). The error ranges for the 12- and 24-layer networks overlap. Errors on the same test points used in Table~\ref{tab:sine} helped select the Gaussian width of $0.16$.

\begin{figure}[ht]
\centering\includegraphics[width=\linewidth]{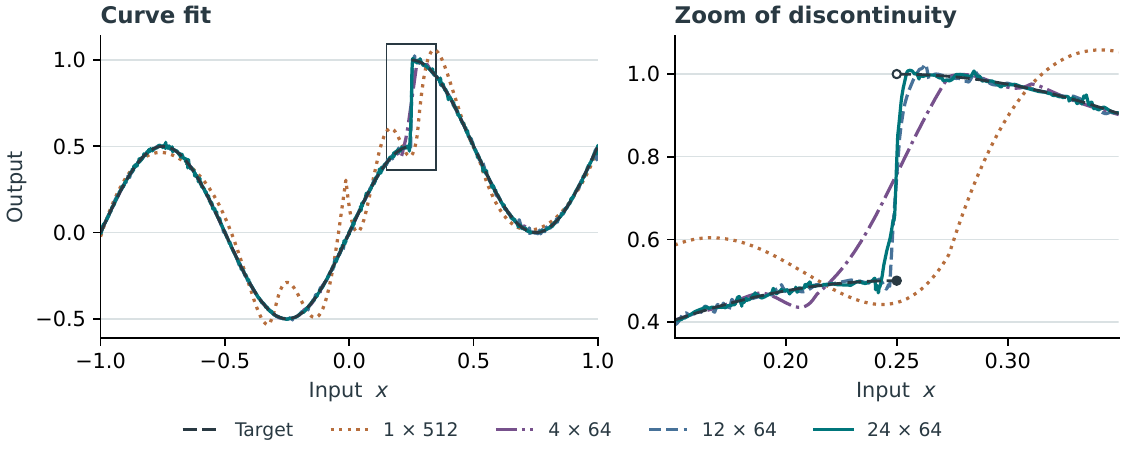}
\caption{Discontinuous sine fitted by four networks with Gaussian width $0.16$ throughout. Each curve shows the run with the median test error for that size. The legend gives hidden layer count $\times$ width. The right panel magnifies the region marked at left.}
\label{fig:sine}
\end{figure}

\begin{table}[ht]
\centering
\caption{Discontinuous sine. Median and range of the test root mean squared error (RMSE) across three seeds for each network size.}
\label{tab:sine}
\begin{tabular}{@{}lrrr@{}}
\toprule
Hidden layers $\times$ width & Parameters & Median RMSE & Min--max RMSE\\
\midrule
$1\times512$ & 1,024 & 0.10257 & 0.09816--0.15642\\
$4\times64$ & 12,608 & 0.02276 & 0.02209--0.02457\\
$12\times64$ & 45,888 & 0.01095 & 0.00867--0.01189\\
$24\times64$ & 95,808 & 0.00961 & 0.00648--0.01250\\
\bottomrule
\end{tabular}
\end{table}

\newpage
\subsection{Implicit Image Representation}
An implicit representation stores an image as a learned function. Give the function a pixel position and it returns a color \citep{sitzmann2020}. This example tests how much image detail a Hebbian class network can reproduce from the two coordinates alone.

The training image is a $128\times128$ crop of the Apollo 17 \emph{Blue Marble} photograph \citep{nasa1972}. The input is a pixel position $(x,y)$ scaled to $[-1,1]^2$. The target is the RGB triple at that pixel. Each of the 12 layers has 432 neurons divided into three Gaussian competition pools of 144, one per color. There are 2,058,912 learned weights and biases.

At each pixel position, layer $\ell$ produces an RGB vector $\mathbf{r}_\ell=(r_{\ell R},r_{\ell G},r_{\ell B})$. Each component is the sum of the signed activities in its color pool (Eq.~\ref{eq:output}). To predict the pixel color, average the 12 red estimates, the 12 green estimates, and the 12 blue estimates separately, then clip and round each result.

All three color pools use Gaussian width $\tau=0.16$ in every layer, the same width as in the curve fit.

\begin{figure}[!ht]
\centering\includegraphics[width=\linewidth]{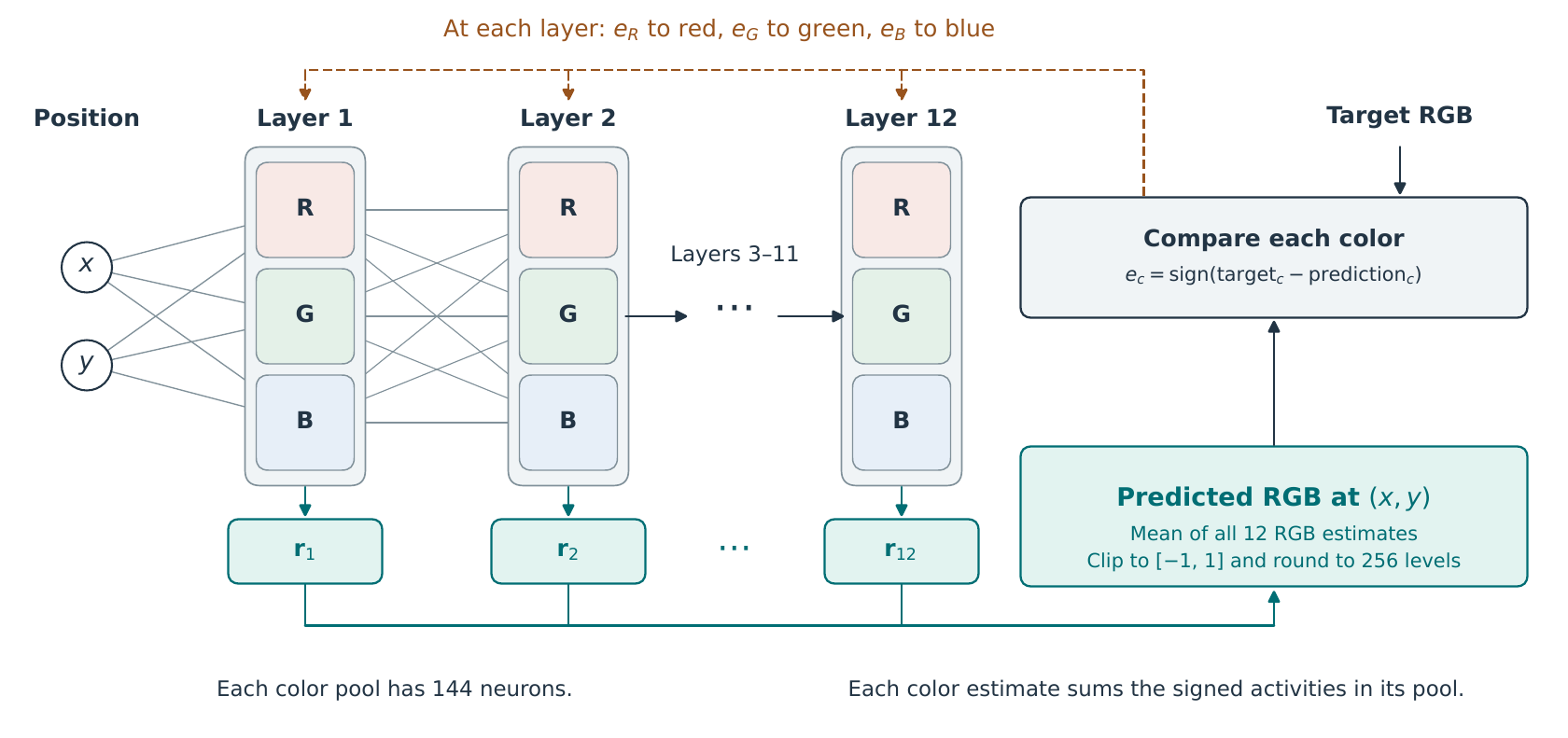}
\caption{Predicting the RGB values at one pixel from its coordinates. Each layer is fully connected to the preceding layer. The three pool sums form the layer's RGB vector $\mathbf{r}_\ell$. The dashed path carries the final error signs to the corresponding pools during training.}
\label{fig:implicit-image}
\end{figure}

For each position the network computes three error signs $(e_R,e_G,e_B)$. A neuron $j$ in the red pool uses only the red error sign, giving $s_j=e_R\sgn(h_j)$ in its update. The green and blue pools use $e_G$ and $e_B$ in the same way (Fig.~\ref{fig:implicit-image}). In successive hidden layers, every neuron connects to all three pools in the preceding layer.

\begin{figure}[ht]
\centering\includegraphics[width=\linewidth]{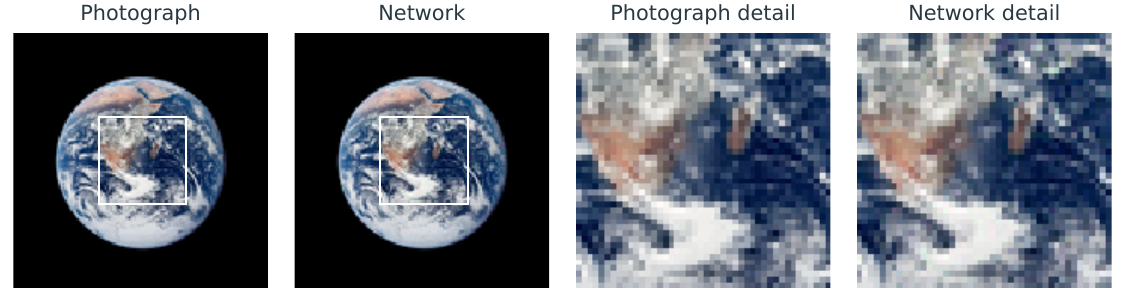}
\caption{The \emph{Blue Marble} photograph and its reconstruction using Gaussian width $0.16$ and per-neuron sign agreement. The two right panels enlarge the same $44\times44$ region marked at left. Photograph courtesy of NASA Johnson Space Center.}
\label{fig:earth}
\end{figure}

\begin{figure}[!htb]
\centering\includegraphics[width=\linewidth]{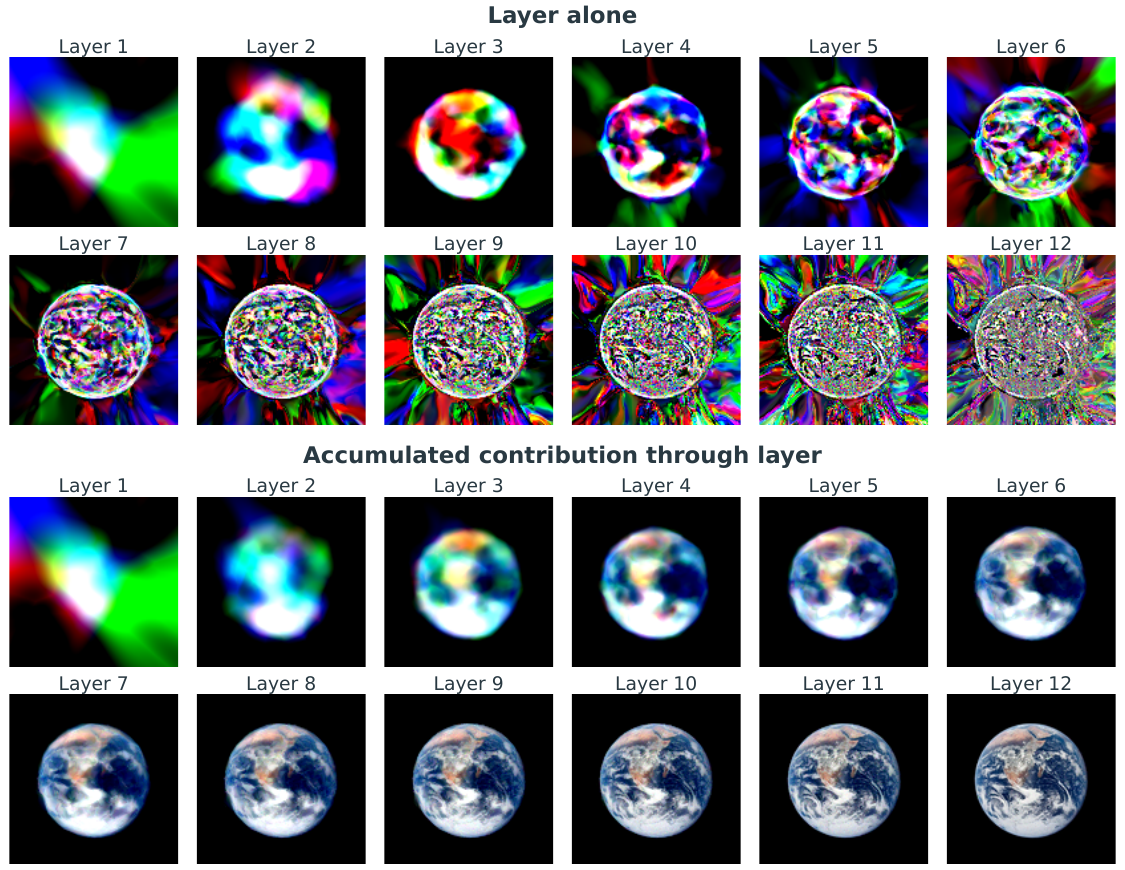}
\caption{Each layer's contribution to the image reconstruction using per-neuron sign agreement. The top two rows show each layer's RGB vector $\mathbf{r}_\ell$ at every pixel, in layer order from 1 to 12. The bottom two rows show the average RGB vector through each layer, $(\mathbf{r}_1+\cdots+\mathbf{r}_\ell)/\ell$. Each image uses the activities from the same forward pass at each pixel. Clipping and rounding follow the sum or average in each panel. The lower right image is the full reconstruction in Figure~\ref{fig:earth}.}
\label{fig:earth-layers}
\end{figure}

The reconstructions in Figures~\ref{fig:earth} and~\ref{fig:earth-layers} come from one run of semi-implicit Lion with per-neuron step sizes set by sign agreement (Eq.~\ref{eq:agreement}). Each neuron compares the signs of the current coactivities on its incoming weights with the signs of their running averages. Training uses all 16,384 pixels for 560 epochs in batches of 128. The shared step starts at $0.004$ and decays along one half cosine. The final checkpoint had the lowest error on the complete image.

With RGB values expressed on $[0,1]$, the sum of squared differences across all 49,152 channel values is 11.42.

Figure~\ref{fig:earth-layers} shows how each layer contributes to the reconstruction.

\newpage
\subsection{Image Generation Using a Dense Autoencoder}
The goal is to learn from a dataset of images and generate new ones. This example uses a Hebbian class network as an autoencoder. The encoder and decoder learn together by reconstructing the training images. After training, the decoder generates new images from sampled embeddings.

Training uses the 162,770 aligned images in the official CelebA training split \citep{liu2015}. Crop each image to a centered square, resize it to $64\times64$ with Lanczos resampling, and scale the RGB values to $[-1,1]$. The encoder subtracts the training-set mean at each of the 12,288 input positions. The target is the scaled, uncentered image.

Each layer connects to every neuron in the preceding layer (Table~\ref{tab:celeba-layers}). Append a constant $1$ to the input vector of each layer. Each neuron has its own weight on that input, its bias. Hebbian Lion updates the bias along with the other incoming weights, using presynaptic activity $1$. The biases start as independent zero-mean normal draws with standard deviation $0.35$. The RGB output layer scales all its initial weights, including its biases, by $0.12$. The five layers contain 81,415,936 learned weights and biases.

\begin{table}[!ht]
\centering
\caption{CelebA autoencoder, in forward order. Where competition is used, all neurons in the layer compete in one pool. The last column counts the output error signs assigned to one neuron during training.}
\label{tab:celeba-layers}
\begin{tabular}{@{}l r l r@{}}
\toprule
Layer & Neurons & Competition & Error signs\\
\midrule
Encoder 1 & 3,072 & Hard top-$2{,}304$ & 8\\
Encoder 2 & 1,536 & Gaussian, $\tau=0.90$ & 16\\
Bottleneck & 256 & None & 96\\
Decoder hidden & 3,072 & Gaussian, $\tau=0.60$ & 8\\
RGB output & 12,288 & None & 1 (its own)\\
\bottomrule
\end{tabular}
\end{table}

The first encoder layer keeps the 2,304 largest activities by magnitude and preserves their signs. In the second encoder layer and the decoder hidden layer, the largest activity magnitude in the layer sets the reference for Gaussian competition (Eq.~\ref{eq:competition}). The bottleneck passes all 256 signed activities directly to the decoder. Each hidden neuron can learn from red, green, and blue output errors. Only the final neurons have a fixed pixel position and color.

\begin{figure}[ht]
\centering\includegraphics[width=\linewidth]{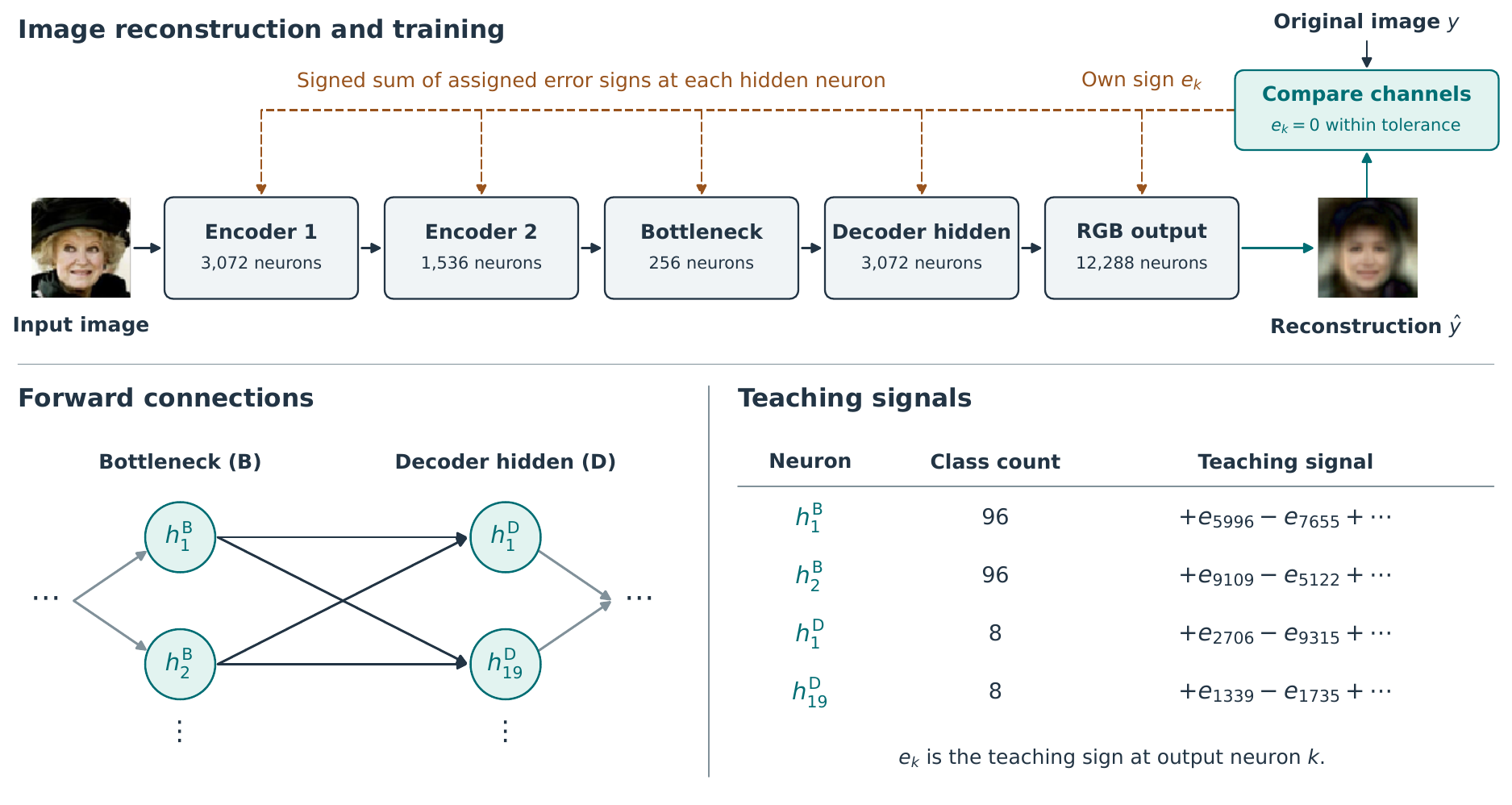}
\caption{The solid arrows show how the CelebA autoencoder reconstructs the first test image after training with 13.5\% tolerance. Only the RGB output layer predicts pixel intensities. During training, comparing the reconstruction with the original image gives one error sign per pixel channel. The dashed arrows carry these signs directly to all five layers. The lower panels show forward connections and teaching signals for two bottleneck neurons (B) and two decoder hidden neurons (D). For example, the first bottleneck neuron adds the error sign of class 5,996, subtracts that of class 7,655, and includes 94 more signed terms.}
\label{fig:auto}
\end{figure}

In the implicit image representation, each layer estimates RGB at one pixel. The network averages those estimates before computing the three error signs (Figure~\ref{fig:implicit-image}). In the autoencoder, each hidden layer passes its activities to the next layer. The output layer alone predicts the image (Figure~\ref{fig:auto}). Each output neuron converts its activity magnitude to one channel intensity (Eq.~\ref{eq:intensity}). Each output neuron compares its predicted intensity with the target at the same pixel and color. Every hidden neuron, including those in both encoder layers and the bottleneck, uses a signed sum from its assigned group of final output errors (Section~\ref{sec:grouped-signs}). These assignments are fixed independently of the competition pools.

A training tolerance lets the network focus its updates on channels with larger errors. Let $I_k$ and $\hat I_k$ be the target and reconstructed intensities of channel $k$ on the $[0,1]$ scale. For a tolerance fraction $p$, the channel's teaching sign is
\begin{equation}
 e_k =
 \begin{cases}
  0, & |I_k-\hat I_k|\le p\max(I_k,0.25),\\
  \sgn(I_k-\hat I_k), & \mathrm{otherwise}.
 \end{cases}
 \label{eq:celeba-tolerance}
\end{equation}
At $p=0$, only an exact match gives zero. At $p=0.135$, the tolerance is 13.5\% of the target intensity, with a minimum allowance of $0.135\times0.25$ for dark channels. For example, a target of 128 on the 8-bit scale allows a difference of up to 17 levels. A channel within tolerance contributes no update to its output neuron and no vote to its assigned hidden neurons on that image.

All five layers use semi-implicit Hebbian Lion for three passes through the training set in minibatches of 128 images. The shared step $\eta_t$ stays at $0.0008$ for the first fifth of training, then follows a half cosine to zero. Each hidden neuron adjusts this step using its votes on the current minibatch (Eq.~\ref{eq:vote-step}). Both runs use the same 512 images from the official validation split to select the checkpoint.

\paragraph{Reconstruction.}
Reconstruction error sums the squared differences over all 12,288 RGB intensities on the $[0,1]$ scale, including errors within the training tolerance. Both runs used the same initialization and minibatch order. Each reached its lowest mean validation error after three passes. Allowing a 13.5\% tolerance reduced that error by 6.6\% (Table~\ref{tab:celeba-tolerance}). Predicting the mean training image gives a mean test error of 930.82.

\begin{table}[ht]
\centering
\caption{Mean reconstruction error per CelebA image on 512 validation images and 19,962 official test images.}
\label{tab:celeba-tolerance}
\begin{tabular}{@{}lrr@{}}
\toprule
Training tolerance & Validation error & Test error\\
\midrule
0\% (exact match) & 167.39 & 163.18\\
13.5\% & 156.37 & 151.32\\
\bottomrule
\end{tabular}
\end{table}

An earlier comparison of step rules used a narrower decoder with 2,040 hidden neurons. Both runs used three competition pools and the same 12,240 output channels for decoder hidden feedback. The vote-based step gave a mean test error of 171.15. Fixing the hidden step at one tenth of the scheduled output step gave 171.74.

\paragraph{Generating with the decoder.}
\citet[Section~4]{ghosh2020} trained deterministic autoencoders by backpropagation, fitted a Gaussian mixture to the training embeddings, and decoded samples from that mixture to generate images, including CelebA images. \citet{samuth2024} sampled a low-rank Gaussian mixture fitted to the embeddings of a pretrained VQ-GAN autoencoder and refined each sample by nearest-neighbor matching before decoding.

To generate images, encode the training images with the three-pass checkpoint from the 13.5\% run and fit a low-rank Gaussian mixture to those embeddings. Project the embeddings onto the eight leading principal directions, scale each direction to unit variance, and use $k$-means to form 16 groups. For each group, compute the mean $\mu_g$ and the leading 64 eigenvectors and eigenvalues of the covariance in the original 256-dimensional embedding space. To draw an image, choose group $g$ with probability proportional to its membership. Let $U_g$ contain its retained eigenvectors and $\Lambda_g$ its retained eigenvalues. Draw 64 independent standard normal values $\epsilon$ and decode
\begin{equation}
 z=\mu_g+0.85\,U_g\Lambda_g^{1/2}\epsilon .
\end{equation}
The factor $0.85$ scales the standard deviations within each group. The decoder maps each sampled embedding to an image.

\begin{figure}[ht]
\centering\includegraphics[width=.58\linewidth]{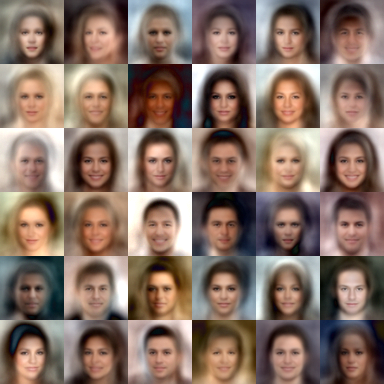}
\caption{The decoder trained with 13.5\% tolerance generated these 36 images using sampling seeds 0 through 35. Facial features are recognizable, though hair and other fine details are often blurred.}
\label{fig:faces}
\end{figure}

\section{Related work}
The classifier of \citet{loverich2026} sums squared activities to score each class. When the correct class leads by too little or another class wins, training reinforces the correct class and suppresses its strongest competitor. For curve fitting and implicit image representation, each layer sums signed activities to estimate each output. The network averages the layer estimates for each output. The sign of the final prediction error teaches the neurons assigned to that output at every depth. \citet{amato2019} assigned groups of hidden convolutional filters to classes and used a teacher value of zero or one in place of the filter's activity in the Hebbian update. Here the neuron keeps its measured activity, and the output error supplies the learning sign. Class-specific groups also appear in \citet{papachristodoulou2024}, who train competing channel groups with a separate classification loss at each layer.

\citet[Section~2.1.1]{frenkel2021} trained an MLP to fit ten cosine functions using error-sign-based direct feedback alignment. A fixed matrix projects the output error signs to the hidden neurons. At each hidden weight, their update multiplies that signal by the input and the derivative of the hidden activation. In the coordinate regressors, the corresponding contribution from one example is $u_i|h_j|e_k$, the input activity times the magnitude of the neuron's activity times its class error sign. Hebbian Lion uses the minibatch average of these contributions to update the weight (Eqs.~\ref{eq:observations}--\ref{eq:adaptive-update}).

\citet{padmani2025} use Forward-Forward learning for regression. They train each layer by gradient descent to distinguish candidate pairs $(x,y)$ inside and outside a tolerance band around the target function. At inference they test multiple values of $y$ for one $x$ and average the accepted values. \citet{liu2026ffr} used competing neuron groups for ordered intervals of the target and combined estimates from several depths. In their model, each hidden layer optimized its own loss. They trained a linear map of the group scores by squared error to obtain the final layer's estimate, confining gradients to that map. In the Hebbian coordinate regressor, the prediction at $x$ is the average of the layer estimates (Eq.~\ref{eq:output}). The final error sign for each output teaches the neurons contributing to that output at every depth.

\citet{qiao1992} used a global scalar error to train the hidden layer of a two-layer optical network without propagating derivatives through the output weights. Their hidden-layer rule suppresses an activity pattern after an error. Their output weights follow a gradient update derived from the output loss.

In the CIFAR-10 denoising autoencoder of \citet[Sections 4.3 and 5.2]{melchior2024}, Hebbian descent changes the loss used to train the output layer. It cancels the derivative of the output activation in the error signal. Those authors trained the output weights by gradient descent and the earlier layers by backpropagation.

For autoencoders, \citet{hinton1988recirculation} trained the encoding and reconstruction connections together without backpropagation. They sent a mixture of the input and its reconstruction through the encoder a second time. The change in hidden activity taught the encoding connections. The reconstruction connections used the numerical change at the visible units, which gives a squared-error gradient for linear visible units.

\citet{teh2000} reconstruct face pairs without backpropagation. In their restricted Boltzmann machine, the same weights connect pixels to hidden units in both directions. Training compares their correlations on observed face pairs and on one-step reconstructions (their Fig.~1 and Eq.~3). \citet{ororbia2022} trained a predictive coding model without backpropagation. Their model repeatedly adjusted its hidden activities while holding an image at the input. Each layer predicted the activity of the layer below it. The authors used stochastic gradient descent for the local weight updates. At the image layer, those updates depended on the activity above and the reconstruction error. After training they fitted a Gaussian mixture to the highest layer and sampled from it to generate images.

\citet[Eq.~12]{fyfe1999} used the sign of a reconstruction error to train a compression network with tied weights. When the error exceeded a tolerance in magnitude, the weight change was proportional to a latent activity times that sign. In the CelebA autoencoder, each output neuron uses its own reconstruction error sign. Groups of those signs teach the hidden neurons throughout the encoder and decoder on the same forward pass.

\section{Conclusion}
Supervised Hebbian class networks can train deep, fully connected networks for regression without backpropagation or gradient descent. A neuron can reinforce or suppress its activity using an error sign from the final prediction. All layers learn together, with each connection using the activities of the neurons it connects.

The same principle can be applied to scalar curve fitting, implicit image representation, and image generation. In the CelebA autoencoder, the signs of the reconstruction errors train the encoder and decoder together. After training, the decoder generates images from samples drawn from a distribution fitted to the learned embeddings.

The same Hebbian weight update trained all three networks, but the choice of step size still required tuning. Sign agreement worked for both coordinate problems. In the autoencoder, setting each hidden neuron's step from its votes gave similar reconstruction error to choosing separate hidden and output steps by hand.

\paragraph{Future work.} The three examples show how to apply the learning rule on a small scale. The image generator uses a fully connected autoencoder. A harder test would be to train a diffusion transformer to predict the noise added to an image's latent representation \citep{peebles2023}. For implicit representation, the next step beyond fitting one image is to learn a 3D scene from photographs and render it from a new viewpoint using a neural radiance field \citep{mildenhall2020}. Another test is text-to-texture generation, where a text prompt describes the desired appearance of a surface and a learned function assigns color to points on it \citep{michel2022}.

Two training choices also need more systematic treatment. \citet{chen2023} developed Lion through a large-scale search for update rules that work with backpropagated gradients. A corresponding search for Hebbian updates could test which rules choose effective steps for different neurons and layers across regression tasks. An earlier CelebA experiment used activity magnitudes at initialization to choose Gaussian widths when combining three pools into one. It used the tuned three-pool model as a reference. An open question is whether the initial activities alone can give a suitable width for each pool on a new task.

\bibliographystyle{tmlr}
\bibliography{references}

@article{loverich2026,
  author = {John Loverich},
  title = {Supervised {Hebbian} Class Networks: Learning Without Backpropagation},
  journal = {arXiv:2611.24314}, year = {2026},
  url = {https://arxiv.org/abs/2611.24314}
}

@inproceedings{peebles2023,
  author = {William Peebles and Saining Xie},
  title = {Scalable Diffusion Models with Transformers},
  booktitle = {International Conference on Computer Vision}, year = {2023},
  url = {https://arxiv.org/abs/2212.09748}
}

@inproceedings{mildenhall2020,
  author = {Ben Mildenhall and Pratul P. Srinivasan and Matthew Tancik and Jonathan T. Barron and Ravi Ramamoorthi and Ren Ng},
  title = {{NeRF}: Representing Scenes as Neural Radiance Fields for View Synthesis},
  booktitle = {European Conference on Computer Vision}, year = {2020},
  url = {https://arxiv.org/abs/2003.08934}
}

@inproceedings{michel2022,
  author = {Oscar Michel and Roi Bar-On and Richard Liu and Sagie Benaim and Rana Hanocka},
  title = {{Text2Mesh}: Text-Driven Neural Stylization for Meshes},
  booktitle = {Conference on Computer Vision and Pattern Recognition}, year = {2022},
  url = {https://threedle.github.io/text2mesh/}
}

@article{oja1982,
  author = {Erkki Oja},
  title = {Simplified neuron model as a principal component analyzer},
  journal = {Journal of Mathematical Biology}, volume = {15}, pages = {267--273},
  year = {1982}, doi = {10.1007/BF00275687}
}

@inproceedings{chen2023,
  author = {Xiangning Chen and Chen Liang and Da Huang and Esteban Real and Kaiyuan Wang and Hieu Pham and Xuanyi Dong and Thang Luong and Cho-Jui Hsieh and Yifeng Lu and Quoc V. Le},
  title = {Symbolic Discovery of Optimization Algorithms},
  booktitle = {Advances in Neural Information Processing Systems}, volume = {36},
  year = {2023}, url = {https://proceedings.neurips.cc/paper_files/paper/2023/hash/9a39b4925e35cf447ccba8757137d84f-Abstract.html}
}

@article{melchior2024,
  author = {Jan Melchior and Robin Schiewer and Laurenz Wiskott},
  title = {Hebbian Descent: A Unified View on Log-Likelihood Learning},
  journal = {Neural Computation}, volume = {36}, number = {9}, pages = {1669--1712},
  year = {2024}, doi = {10.1162/neco_a_01684}
}

@inproceedings{teh2000,
  author = {Yee Whye Teh and Geoffrey E. Hinton},
  title = {Rate-coded Restricted {Boltzmann} Machines for Face Recognition},
  booktitle = {Advances in Neural Information Processing Systems}, volume = {13},
  year = {2000}, url = {https://www.stats.ox.ac.uk/~teh/research/unsup/nips2000.pdf}
}

@article{ororbia2022,
  author = {Alexander Ororbia and Daniel Kifer},
  title = {The neural coding framework for learning generative models},
  journal = {Nature Communications}, volume = {13}, pages = {2064},
  year = {2022}, doi = {10.1038/s41467-022-29632-7}
}

@inproceedings{ghosh2020,
  author = {Partha Ghosh and Mehdi S. M. Sajjadi and Antonio Vergari and Michael J. Black and Bernhard Sch{\"o}lkopf},
  title = {From Variational to Deterministic Autoencoders},
  booktitle = {International Conference on Learning Representations},
  year = {2020}, url = {https://arxiv.org/abs/1903.12436}
}

@inproceedings{samuth2024,
  author = {Benjamin Samuth and Julien Rabin and Fr{\'e}d{\'e}ric Jurie and David Tschumperl{\'e}},
  title = {A Low Rank {Gaussian} Mixture Latent Model for Face Generation},
  booktitle = {International Conference on Pattern Recognition},
  pages = {334--349}, year = {2024},
  url = {https://tschumperle.users.greyc.fr/publications/tschumperle_icpr24.pdf}
}

@inproceedings{liu2015,
  author = {Ziwei Liu and Ping Luo and Xiaogang Wang and Xiaoou Tang},
  title = {Deep Learning Face Attributes in the Wild},
  booktitle = {IEEE International Conference on Computer Vision},
  year = {2015}, doi = {10.1109/ICCV.2015.425}
}

@misc{nasa1972,
  author = {{NASA Johnson Space Center}},
  title = {The Blue Marble. {Apollo} 17 photograph {AS17-148-22727}},
  year = {1972}, url = {https://science.nasa.gov/resource/the-blue-marble/}
}

@article{qiao1992,
  author = {Yong Qiao and Demetri Psaltis},
  title = {Local learning algorithm for optical neural networks},
  journal = {Applied Optics}, volume = {31}, number = {17}, pages = {3285--3288},
  year = {1992}, doi = {10.1364/AO.31.003285}
}

@article{padmani2025,
  author = {Shivam Padmani and Akshay Joshi},
  title = {Function regression using the forward forward training and inferring paradigm},
  journal = {arXiv:2510.06762}, year = {2025},
  url = {https://arxiv.org/abs/2510.06762v2}
}

@article{liu2026ffr,
  author = {Xinyang Liu and Xuanyu Liang and Shiqi Ding and Boyang Li and Zhiqiang Que and Jiayang Li and Guosheng Hu},
  title = {{FFR}: Forward-Forward Learning for Regression},
  journal = {arXiv:2606.03927}, year = {2026},
  url = {https://arxiv.org/abs/2606.03927v2}
}

@inproceedings{hinton1988recirculation,
  author = {Geoffrey E. Hinton and James L. McClelland},
  title = {Learning Representations by Recirculation},
  booktitle = {Neural Information Processing Systems},
  publisher = {American Institute of Physics}, pages = {358--366}, year = {1988},
  url = {https://stanford.edu/~jlmcc/papers/HintonMcC88.pdf}
}

@article{shen2018,
  author = {Jie Shen and Ping Li},
  title = {A Tight Bound of Hard Thresholding},
  journal = {Journal of Machine Learning Research}, volume = {18}, number = {208},
  pages = {1--42}, year = {2018}, url = {https://jmlr.org/papers/v18/16-299.html}
}

@article{frenkel2021,
  author = {Charlotte Frenkel and Martin Lefebvre and David Bol},
  title = {Learning Without Feedback: Fixed Random Learning Signals Allow for Feedforward Training of Deep Neural Networks},
  journal = {Frontiers in Neuroscience}, volume = {15}, pages = {629892},
  year = {2021}, doi = {10.3389/fnins.2021.629892}
}

@article{crafton2019,
  author = {Brian Crafton and Abhinav Parihar and Evan Gebhardt and Arijit Raychowdhury},
  title = {Direct Feedback Alignment With Sparse Connections for Local Learning},
  journal = {Frontiers in Neuroscience}, volume = {13}, pages = {525},
  year = {2019}, doi = {10.3389/fnins.2019.00525}
}

@article{jacobs1988,
  author = {Robert A. Jacobs},
  title = {Increased Rates of Convergence Through Learning Rate Adaptation},
  journal = {Neural Networks}, volume = {1}, number = {4}, pages = {295--307},
  year = {1988}, doi = {10.1016/0893-6080(88)90003-2}
}

@inproceedings{fyfe1999,
  author = {Colin Fyfe and Bogdan Gabrys},
  title = {{$\varepsilon$}-Insensitive Unsupervised Learning},
  booktitle = {International Conference on Neural Networks and Artificial Intelligence},
  pages = {10--18}, year = {1999}, url = {https://eprints.bournemouth.ac.uk/9641/1/Fyfe_Gabrys_ICNNAI99.pdf}
}

@inproceedings{sitzmann2020,
  author = {Vincent Sitzmann and Julien N. P. Martel and Alexander W. Bergman and David B. Lindell and Gordon Wetzstein},
  title = {Implicit Neural Representations with Periodic Activation Functions},
  booktitle = {Advances in Neural Information Processing Systems}, volume = {33},
  year = {2020}, url = {https://www.vincentsitzmann.com/siren/}
}

@article{papachristodoulou2024,
  author = {Andreas Papachristodoulou and Christos Kyrkou and Stelios Timotheou and Theocharis Theocharides},
  title = {Convolutional Channel-Wise Competitive Learning for the {Forward-Forward} Algorithm},
  journal = {Proceedings of the AAAI Conference on Artificial Intelligence}, volume = {38}, number = {13},
  pages = {14536--14544}, year = {2024}, doi = {10.1609/aaai.v38i13.29369}
}

@inproceedings{journe2023,
  author = {Adrien Journ{\'e} and Hector {Garcia Rodriguez} and Qinghai Guo and Timoleon Moraitis},
  title = {Hebbian Deep Learning Without Feedback},
  booktitle = {International Conference on Learning Representations},
  year = {2023}, url = {https://arxiv.org/abs/2209.11883}
}

@inproceedings{nokland2016,
  author = {Arild N{\o}kland},
  title = {Direct Feedback Alignment Provides Learning in Deep Neural Networks},
  booktitle = {Advances in Neural Information Processing Systems}, volume = {29},
  year = {2016},
  url = {https://proceedings.neurips.cc/paper_files/paper/2016/hash/d490d7b4576290fa60eb31b5fc917ad1-Abstract.html}
}

@article{lemouel2014,
  author = {{Le Mouel}, Charlotte and Kenneth D. Harris and Pierre Yger},
  title = {Supervised Learning with Decision Margins in Pools of Spiking Neurons},
  journal = {Journal of Computational Neuroscience}, volume = {37}, number = {2},
  pages = {333--344}, year = {2014}, doi = {10.1007/s10827-014-0505-9}
}

@article{zenke2018,
  author = {Friedemann Zenke and Surya Ganguli},
  title = {{SuperSpike}: Supervised Learning in Multilayer Spiking Neural Networks},
  journal = {Neural Computation}, volume = {30}, number = {6},
  pages = {1514--1541}, year = {2018}, doi = {10.1162/neco_a_01086}
}

@inproceedings{amato2019,
  author = {Giuseppe Amato and Fabio Carrara and Fabrizio Falchi and Claudio Gennaro and Gabriele Lagani},
  title = {{Hebbian} Learning Meets Deep Convolutional Neural Networks},
  booktitle = {Image Analysis and Processing -- ICIAP 2019},
  pages = {324--334}, year = {2019}, doi = {10.1007/978-3-030-30642-7_29}
}

\end{document}